\documentclass[11pt]{article}

\usepackage[preprint]{acl}

\usepackage{times}
\usepackage{latexsym}

\usepackage[T1]{fontenc}
\usepackage{amssymb}
\usepackage{amsmath}

\usepackage{booktabs}
\usepackage{multirow}
\usepackage[table]{xcolor}
\usepackage{graphicx}
\usepackage{subcaption}
\definecolor{lightblue}{RGB}{224, 240, 255}
\usepackage[utf8]{inputenc}

\usepackage{microtype}

\usepackage{inconsolata}

\usepackage{graphicx}

\title{How to Guide Relation-Free Graphs? Coverage-Aware Graph Retrieval-Augmented Generation via Syntax-Constrained Propagation}

\author{Jiyu Tian \\
  Nanyang Technological University\\
  Sigapore \\
  \texttt{N2606547H@e.ntu.edu.sg} \\\And
  Liming Chen \\
Dalian University of Technology\\
  China \\
  \texttt{limingchen0922@dlut.edu.cn} \\}

\begin{document}
\maketitle
\begin{abstract}
Relation-free graph-based retrieval-augmented generation avoids complex relationship extraction and is crucial for improving large language model performance. However, while existing methods reduce offline indexing costs, they are prone to relation mismatch during graph propagation and overlook the diverse coverage of evidence across query relationships. To address these issues, we propose SynCoRAG, a lightweight graph retrieval method that integrates \textbf{Syn}tactic constraints and evidence \textbf{Co}verage awareness. Specifically, we first construct a relation-free syntactic hierarchical graph that incorporates syntactic knowledge in the offline indexing stage and use syntactic relation matching as a complementary constraint beyond semantic similarity in the online propagation stage, which achieves relation-aware entity activation while maintaining linear scalability. Furthermore, we design a coverage-aware evidence retrieval mechanism that uses Personalized PageRank to recall globally relevant passages and then evaluates the marginal coverage gain of candidate passages for different query relations in the local context, thereby balancing retrieval relevance and relation completeness. We conduct large-scale experiments on 4 multi-hop question answering benchmark datasets. Experimental results show that SynCoRAG improves performance under a limited budget and provides a competitive solution for multi-hop retrieval on relation-free graphs.
\end{abstract}

\section{Introduction}

Retrieval-augmented generation (RAG) can incorporate knowledge from external corpora to improve the reasoning accuracy of large language models (LLMs) \cite{survey1,ets,survey2}. Traditional RAG methods typically split documents into independent chunks and then perform semantic similarity retrieval, which makes it difficult to capture associations distributed across different documents and easily misses critical bridging evidence when dealing with complex multi-hop reasoning tasks \cite{retrieval,instructrag,BowenJin}. Graph-based retrieval-augmented generation (GraphRAG) methods can extract entity triples from the original corpus and construct knowledge graphs to support cross-passage multi-hop reasoning \cite{graphrag,gfmrag,ketrag}. However, offline relation extraction usually incurs high computational and storage overhead, which makes such methods difficult to scale efficiently to large-scale documents \cite{lightrag,logicrag}.

\begin{figure}
\centering
\includegraphics[width=\linewidth]{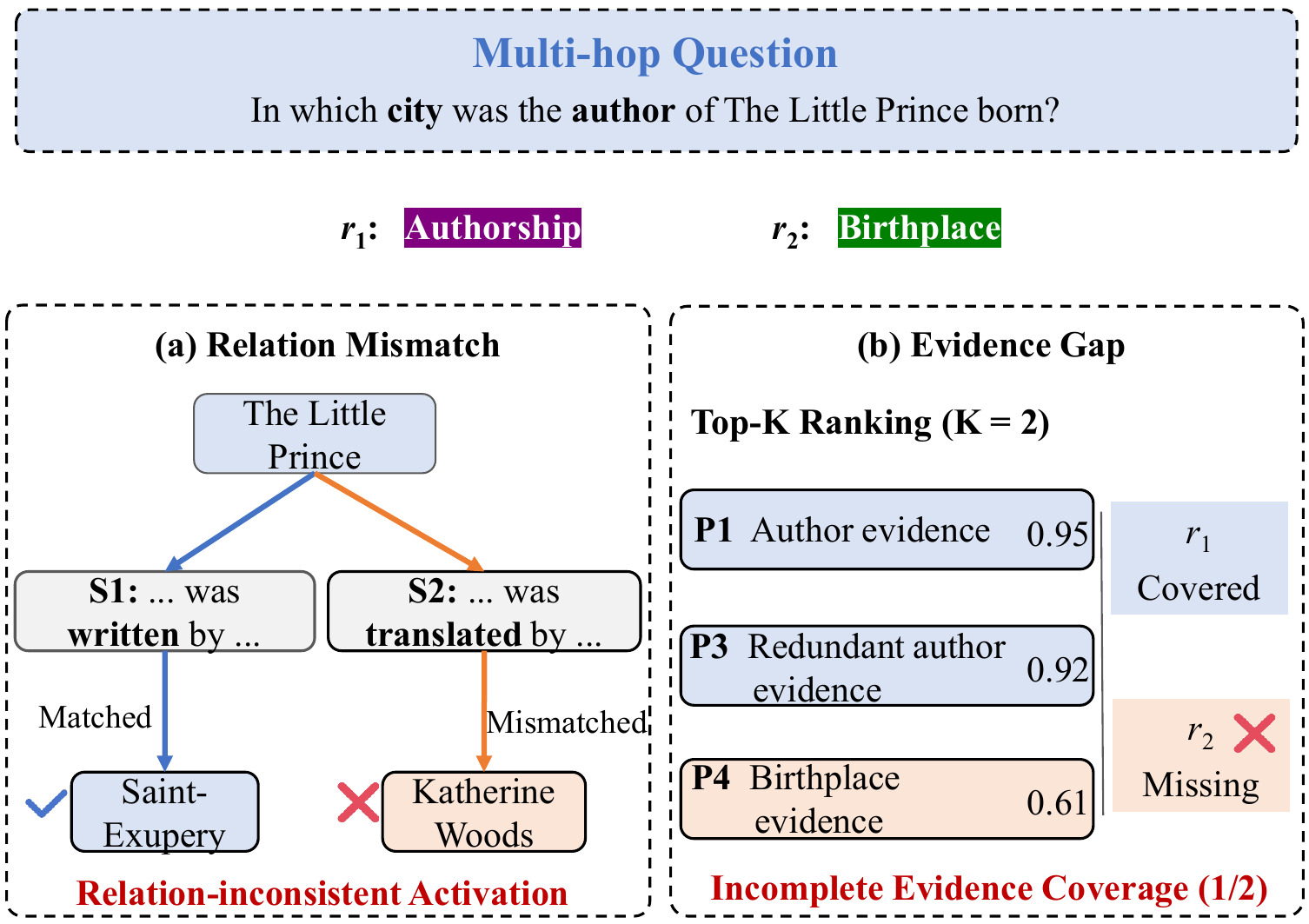}
\caption{Two limitations of relation-free GraphRAG in multi-hop retrieval: (a) Relation mismatch causes the activation of relationally inconsistent entities. (b) Evidence gap arises when global ranking favors redundant passages over complementary evidence.}
\label{intro}
\end{figure}

Recently, relation-free GraphRAG methods have emerged that do not require relation extraction. Instead, they construct lightweight graph indexes through entity co-occurrence, and retrieve the evidence required by multi-hop queries under a limited context budget, which effectively avoids the high cost of traditional GraphRAG in the offline graph construction stage and preserves cross-passage graph retrieval capability. For example, MGranRAG \cite{mgranrag} constructs a multi-granularity graph based on the hierarchical containment relations among passages, sentences, and phrases. LinearRAG \cite{linearrag} connects entities to sentences and passages respectively and constructs a tri-graph of entities, sentences, and passages. FlowRAG \cite{flowrag} introduces passage summary nodes generated by LLMs, building on the tri-graph and extending it into a four-level graph structure of passages, summaries, sentences, and entities.

However, existing relation-free GraphRAG methods still have two main limitations in multi-hop reasoning. First, existing methods generally suffer from relation mismatch. Offline graph construction omits relation extraction, but deprives graph propagation of the ability to discriminate the true relations required by the query and easily leads to incorrect activation of entities that are semantically similar or co-occurring but whose relations do not satisfy the query conditions, thereby undermining retrieval accuracy \cite{kgp,graphflow,leanrag}. Second, existing methods generally suffer from the evidence gap. Existing passage global importance ranking strategies cannot perceive the coverage status of selected evidence over each sub-relation of the query. Truncating solely by global scores may cause multiple high-scoring passages to concentrate on the same query relation, which both occupies the token budget and misses factual support for other critical sub-relations, thereby breaking the chain of multi-hop reasoning \cite{setr,hipporag2,pathrag}.

To address the limitations above, we propose SynCoRAG, a relation-aware and evidence-gap-driven lightweight graph retrieval method for multi-hop question answering. Specifically, we first construct a syntactic hierarchical graph in the offline stage, use lightweight models to extract low-cost syntactic knowledge such as predicate tokens, dependency directions, and negation markers, and integrate this knowledge into the relation-free tri-graph. In the online retrieval stage, we use lightweight syntactic knowledge matching as a constraint on entity activation during garph propagation to suppress relation mismatch. Furthermore, to alleviate the evidence gap, we design a coverage-aware evidence retrieval mechanism, which screens candidate passages through global Personalized PageRank, further evaluates the marginal coverage gains for different query relations, selects the final evidence set within a limited token budget, and passes it to a fixed-parameter LLM for answer generation. Extensive experiments show that SynCoRAG maintains high efficiency while outperforming existing advanced baselines in retrieval performance. Our main contributions are summarized as follows:

\begin{enumerate}
\item We identify relation mismatch caused by entity co-occurrence and the evidence gap caused by fixed retrieval, and revisit multi-hop retrieval in relation-free GraphRAG from relation consistency and evidence coverage.
\item We propose relation-constrained graph propagation based on lightweight syntactic knowledge, which leverages query relation constraints to achieve fine-grained evidence discovery without extracting complex relational graphs.
\item We design coverage-aware retrieval that combines global recall with local context selection, and jointly evaluates the importance and relation coverage of candidate passages to suppress missing relations.
\item We conduct extensive experiments on multiple multi-hop question answering benchmarks, which verify that SynCoRAG improves retrieval performance under a limited budget and provides a new solution for relation-free graph retrieval.
\end{enumerate}

\section{Related Work}
\subsection{Graph Retrieval-Augmented Generation}
GraphRAG can capture cross-document query relations and remedy the deficiency of similarity retrieval in multi-hop reasoning. According to whether offline graph construction explicitly extracts entity relations, GraphRAG can be divided into relation-aware and relation-free categories.

Relation-aware GraphRAG supports multi-hop traversal by extracting triples or hierarchical topic structures. GraphRAG \cite{graphrag} and RAPTOR \cite{paptor} construct hierarchical structures through recursive clustering and summarization. GFM-RAG \cite{gfmrag} uses graph neural networks to improve the generalization ability of multi-hop subgraph retrieval. HippoRAG \cite{hipporag} and HippoRAG2 \cite{hipporag2} exploit Personalized PageRank to discover multi-hop paths. LightRAG \cite{lightrag} combines entity relations with topic indexing to achieve dual-level retrieval. LogicRAG \cite{logicrag} dynamically constructs a query into a directed acyclic logic graph during inference. MemGraphRAG \cite{memgraphraf} builds a three-layer memory graph through multiple agents and performs hierarchical retrieval. UnifiedMem \cite{unifiedmem} proposes a unified memory framework and analyzes the benefits and costs of graph structures under different reasoning complexities.
Relation-free GraphRAG relies on entity co-occurrence to construct graph indexes and preserves the original context. MGranRAG \cite{mgranrag} constructs a hierarchical graph according to passages, sentences, and phrases and performs iterative retrieval. LinearRAG \cite{lightrag} uses only named entity recognition to construct a tri-graph and combines semantic bridging with Personalized PageRank to achieve multi-hop recall. FlowRAG \cite{flowrag} introduces passage summaries to construct a four-level heterogeneous graph and uses frequency-aware weighted flow to extract reasoning paths.

Although relation-free graph retrieval is efficient, omitting relation modeling easily causes relation mismatch. Therefore, we need to introduce query-aware relation constraints and optimize evidence coverage while maintaining efficiency.

\subsection{Evidence Coverage in Retrieval}
Since evidence for multi-hop question-answering is scattered across different paragraphs, retrieval methods must ensure both paragraph relevance and evidence coverage for each subquery relationship. Existing evidence-coverage methods fall into question- and set-level selection.

Query decomposition methods decompose complex questions into single-hop sub-questions and guide retrievers to acquire evidence step by step. DecompRC \cite{decomprc} decomposes questions according to reasoning types, solves them with single-hop models, and then reranks and filters answers. ChainRAG \cite{chainrag} combines a sentence graph with a LLM to alternately retrieve, answer, and rewrite sub-questions, which completes bridging evidence. POQD \cite{poqd} optimizes decomposition prompts and filters irrelevant tokens, which aligns sub-queries with multi-vector retrieval objectives. QD-R \cite{qdr} uses preference optimization and sub-question reranking to improve recall and reduce hallucination.

Set-level evidence selection can go beyond pointwise ranking and static truncation, balancing relevance and diversity within a limited budget. MMR \cite{mmr} suppresses document redundancy by maximizing query relevance and marginal difference. Setwise \cite{setwise} jointly evaluates a set of candidate documents and uses heap sorting to select subsets, reducing reranking overhead. SetR \cite{setr} identifies the multi-dimensional requirements of a query and jointly selects complementary evidence. G-Retriever \cite{gretriever} models subgraph retrieval as Steiner tree optimization to balance relevance and connectivity. PathRAG \cite{pathrag} filters redundant paths through flow pruning. HiGoE \cite{higoe} constructs an evidence graph and uses Personalized PageRank diffusion to improve overall coverage.

However, existing methods that select passages solely based on global scores cannot assess the coverage status of selected evidence for each query sub-relation, which can cause high-scoring passages to concentrate on a single relation and break the chain of multi-hop reasoning.

\section{Problem Formulation}
Given a corpus $\mathcal{P}$ composed of original passages, each passage $p \in \mathcal{P}$ contains several sentences, and the set of all sentences and the set of entities are denoted by $\mathcal{S}$ and $\mathcal{E}$, respectively. For a multi-hop query $q$, its structured information is represented as a set of relation constraints $\mathcal{Q}=\{r_1,\ldots,r_m\}$, where each query relation $r_i$ contains subject, predicate, object, and negation information. Since the key evidence required for multi-hop question answering is usually scattered across multiple passages, an ideal evidence set should both provide corpus support for the query and cover all relation constraints in $\mathcal{Q}$ as much as possible, which avoids missing intermediate relations and breaking the reasoning chain. 

Our objective is to retrieve a reliable and complete set of original evidence $\mathcal{D} \subseteq \mathcal{P}$ from the corpus within a limited token budget $B$. The system then feeds query $q$ and evidence set $\mathcal{D}$ into a fixed-parameter LLM $g$ to generate the final answer $y=g(q,\mathcal{D})$.

\section{Methodology}

\begin{figure*}
\centering
\includegraphics[width=0.98\linewidth]{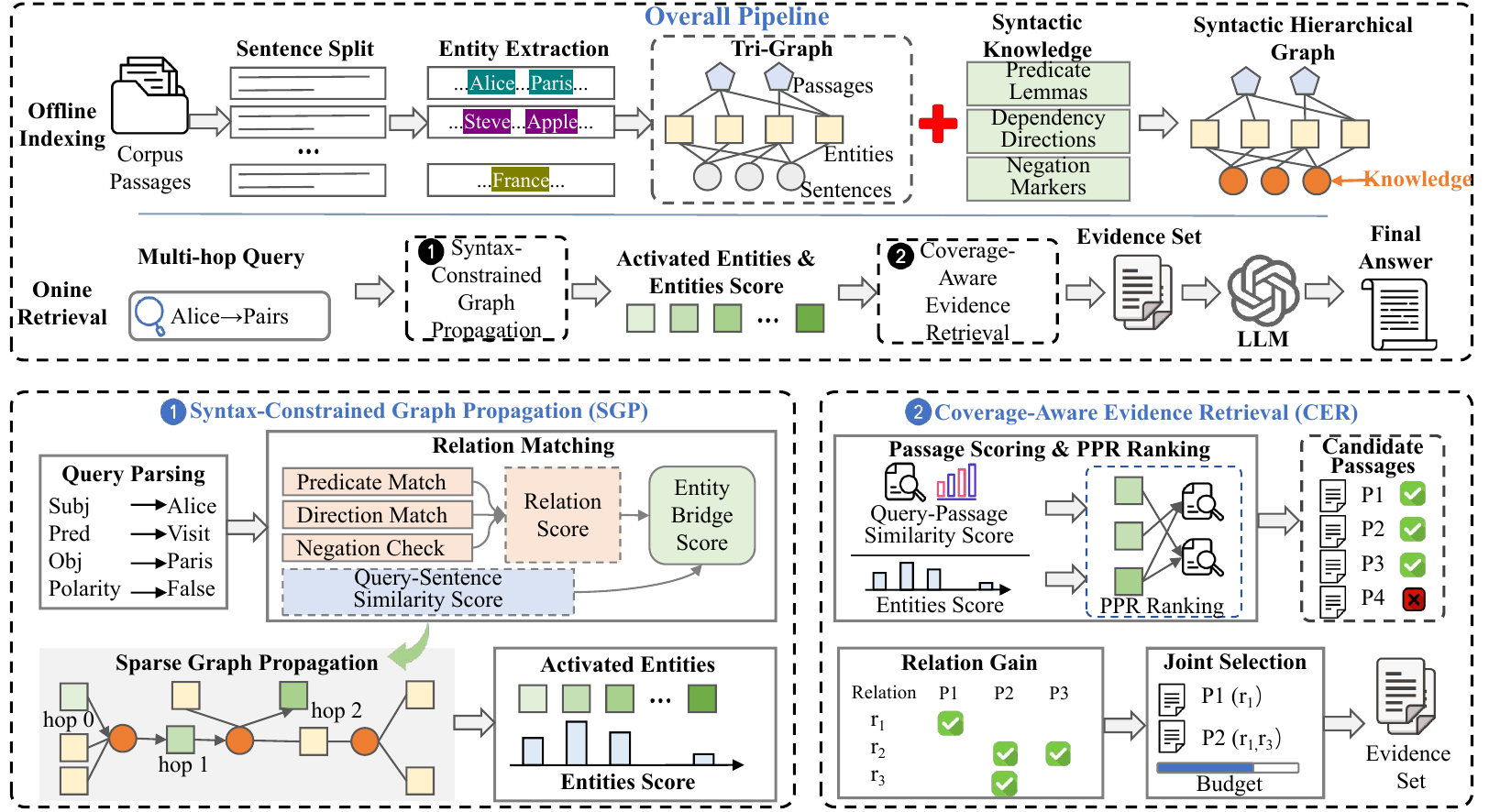}
\caption{Overview of SynCoRAG. During offline indexing, SynCoRAG constructs a lightweight syntactic hierarchical graph enriched with predicate lemmas, dependency roles, and negation markers. During online retrieval, syntax-constrained graph propagation identifies relation-relevant entities, while coverage-aware evidence retrieval integrates global passage importance and relation contribution gains to select complementary evidence for answer generation.}
\label{framework}
\end{figure*}

\subsection{Syntax-Constrained Graph Propagation}
\subsubsection{Syntactic Hierarchical Graph}
To improve retrieval efficiency and alleviate relation mismatch, we construct a lightweight Syntactic Hierarchical Graph (SHG) in the offline indexing stage. Specifically, we first split the passage set $\mathcal{P}$ into a sentence set $\mathcal{S}$ and perform named entity recognition with lightweight models (e.g., spaCy) to obtain an entity set $\mathcal{E}$. Then, we construct a relation-free tri-graph $\mathcal{G}^{\prime}$ through connections between entities and sentences and between entities and passages. Unlike existing methods, SynCoRAG introduces syntactic knowledge into $\mathcal{G}^{\prime}$ at low computational cost, stores this knowledge as a sentence knowledge set $\mathcal{K}=\{\mathcal{G}_p,\mathcal{G}_d,\mathcal{G}_n\}$, and associates it with the corresponding entity-sentence connections to form the SHG $\mathcal{G}$. The syntactic knowledge includes predicate lemmas, dependency roles, and negation markers.

\textbf{Predicate Lemmas $\mathcal{G}_p$:} The predicate lemma knowledge identifies tokens whose part-of-speech tags are VERB or AUX in a sentence and stores their lemmatized forms. During online retrieval, this knowledge is used for predicate matching to distinguish different relation descriptions rather than relying only on semantic similarity between sentences.

\textbf{Dependency Direction $\mathcal{G}_d$:} The dependency role knowledge records dependency labels of entities and provides local syntactic information such as subject and object. During online retrieval, this knowledge is used to judge whether the role of a candidate entity is compatible with the direction of a query relation, which lowers the priority of candidate paths with inconsistent directions.

\textbf{Negation Markers $\mathcal{G}_n$:} The negation marker knowledge checks whether a sentence contains a token with dependency label neg or explicit negation expressions such as not and never, and records a sentence-level negation marker. During online retrieval, this marker is used in relation compatibility assessment to identify potential conflicts between some positive queries and negative sentences.

Notably, syntactic knowledge is extracted in batches in the offline stage and does not require additional calls to LLMs. Additional syntactic parsing incurs some offline computation and storage overhead but avoids the cost of complete factual triple extraction. Therefore, SynCoRAG maintains lightweight graph construction and provides reusable local language knowledge for subsequent relation-guided path propagation.

\subsubsection{Relation-Constrained Graph Propagation}
In the online retrieval stage, SynCoRAG first uses lightweight models to parse query $q$, extract entities, relation predicates, and their dependency structures, and obtain a relation constraint set $\mathcal{Q}=\{r_1,\ldots,r_m\}$ to achieve relation-aware entity propagation on the lightweight graph. The system then obtains the candidate sentence set $\mathcal{S}(e_{\ell})$ corresponding to the current entity $e_{\ell}$ through SHG and jointly evaluates semantic relevance and relation compatibility for each bridge connection $(e_{\ell},s,e_j)$. Semantic matching uses a frozen encoder $f(\cdot)$ to compute the cosine similarity $\mathrm{sim}(f(s),f(q))$ between a candidate sentence and the original query. Relation compatibility is evaluated through the following three lightweight syntactic signals.

\begin{itemize}
	\item \textbf{Predicate Matching.} Predicate matching adopts a corpus-driven semantic relation matching mechanism. In the offline stage, we extract valid predicate lemmas from the corpus, construct a relation vocabulary set $\mathcal{V}_R$, and cache their semantic vectors and the inverted indexes of the corresponding sentences. In the online stage, we compute the cosine similarity $\rho(r_i,u)$ between a query relation predicate and a corpus lemma and retain matches whose score satisfies $\kappa(r_i,u)>\tau$ through a threshold $\tau$. The predicate matching score is defined as $\max_{u\in\mathcal{G}_p(s)}\kappa(r_i,u)$, and the score for an empty predicate set is $0$.
	
	\item \textbf{Dependency Direction Matching.} Dependency direction matching uses the dependency parse tree of the query to locate the dependency labels of known entities and variables to be solved with respect to the target predicate and maps them to coarse-grained syntactic roles such as subject, object, and oblique. With the role of a known entity as the start role and the role of the variable to be solved as the target role, we construct an ordered compatible role pair set $\Gamma(r_i)$. For a candidate bridge connection, we judge whether $(\mathcal{G}_d(e_{\ell},s),\mathcal{G}_d(e_j,s))$ belongs to $\Gamma(r_i)$. If reliable role pairs cannot be obtained, we set $\Gamma(r_i)=\varnothing$ and provide no additional role matching gain.
	
	\item \textbf{Negation Constraint.} The negation constraint identifies explicit negation markers in a sentence in the offline stage and locates their associated predicates along the dependency tree to construct a set of negated predicates $\mathcal{G}_n^p(s)$. In the online stage, the negation constraint identifies the negation state of a query relation with the same syntactic rules and checks whether the candidate predicate matching the query relation is negated. When the negation state of the matched predicate is inconsistent with the query relation, we set the polarity compatibility coefficient $\gamma_{r_i}(s)=0$, and otherwise we set it to $1$. This constraint only suppresses predicate and role matching gains and does not directly filter candidate sentences.
\end{itemize}

Based on the above signals, the relation compatibility score of a bridge connection $(e_{\ell},s,e_j)$ is defined as

\begin{equation}
\begin{aligned}
& R(e_{\ell}, s, e_j \mid r_i) \\
& \quad = \gamma_{r_i}(s)\Big(w_1 \max\nolimits_{u\in\mathcal{G}_p(s)}\kappa(r_i,u) \\
& \quad + w_2 \mathbb{I}\big[(\mathcal{G}_d(e_{\ell}), \mathcal{G}_d(e_j)) \in \Gamma(r_i)\big]\Big) \\
& \quad + w_3 \mathrm{sim}(f(s), f(q))
\end{aligned}
\end{equation}

where $\gamma_{r_i}(s)\in\{0,1\}$, the cosine similarity is clamped to $[0,1]$, and the weights satisfy $w_1+w_2+w_3=1$, which ensures $R\in[0,1]$. Predicate matching measures the semantic compatibility of relation expressions, dependency direction matching provides propagation direction constraints, negation constraint suppresses potential polarity conflicts, and query semantic similarity always preserves basic semantic relevance. Finally, the propagation activation contribution of candidate entity $e_j$ is obtained by multiplying the current entity activation score with the bridging score.

\subsubsection{Fast Sparse Matrix Multiplication}

To avoid explicit path traversal, SynCoRAG implements multi-hop entity propagation as role-decoupled sparse matrix multiplication. The initial entity activation vector $a_{r_i}^{0}$ is initialized according to the semantic similarity between query entities and the corresponding entities in the graph. In the offline stage, the system splits the sentence-entity mention matrix according to the dependency roles of entities, constructs sparse submatrices, and pre-stores sentence-level predicate and negation information. In the online stage, based on the matching results in the previous section, the system constructs sentence-level generic propagation weights $\tilde{\sigma}_{r_i}=w_1(\gamma_{r_i}\odot p_{r_i})+w_3\sigma_q$, where $p_{r_i}[s]=P(r_i,s)$, $\sigma_q[s]=\mathrm{sim}(f(s),f(q))$, and $\gamma_{r_i}[s]=\gamma_{r_i}(s)$. To eliminate the contribution of an entity returning to itself through the same sentence, the system further computes the self-loop elimination term $a_{\mathrm{self}}^{t-1}=(M^\top\tilde{\sigma}_{r_i})\odot a_{r_i}^{t-1}$. For a query relation $r_i\in\mathcal{Q}$, the entity activation vector at the $t$-th hop is updated as

\begin{equation}
\begin{aligned}
& a_{r_i}^{t} = \mathrm{MAX}\Big(
M^\top\big(\tilde{\sigma}_{r_i}\odot(M a_{r_i}^{t-1})\big) - a_{\mathrm{self}}^{t-1} \\
& \quad + w_2 \sum_{(u,v)\in\Gamma(r_i)}
M_v^\top\big(\gamma_{r_i}\odot(M_u a_{r_i}^{t-1})\big), \\
& \qquad a_{r_i}^{t-1} \Big)
\end{aligned}
\end{equation}

where $M$ is the binary sentence-entity mention matrix, $M_u$ and $M_v$ are the sparse submatrices corresponding to dependency roles $u$ and $v$, respectively, and $\Gamma(r_i)$ is the ordered compatible role pair set. Here $p_{r_i},\sigma_q\in[0,1]^{|\mathcal{S}|}$, $\gamma_{r_i}\in\{0,1\}^{|\mathcal{S}|}$, and $w_1,w_2,w_3$ are normalized weights. The above update involves two propagation mechanisms. Generic propagation uses predicate matching and query semantic similarity to propagate currently activated entities to co-occurring entities. Role-constrained propagation uses sparse submatrices to transfer activation scores along compatible dependency role directions. $\mathrm{MAX}(\cdot)$ denotes the element-wise maximum operation, which retains the historical maximum activation score. After each hop iteration, the system uses a threshold $\delta$ to prune subsequent propagation candidates with low activation, which reduces computational overhead.

Notably, the above lightweight syntactic matching is not strict filtering but serves as an additive gain term to semantic similarity. Even when predicate or dependency role matching fails, candidate entities can still participate in generic propagation through query semantic similarity. If compatible relation cues exist, additional propagation gain is obtained. After propagation, the system takes the element-wise maximum over the activation vectors of all query relations $a=\max_{r_i\in\mathcal{Q}}a_{r_i}^{T}$ to obtain the activated entity set $\mathcal{E}_a$ and its importance scores $\{a(e)\mid e\in\mathcal{E}_a\}$, which are used for subsequent global context-aware retrieval.

\subsection{Coverage-Aware Evidence Retrieval}
\subsubsection{Global Passage Retrieval}
For a passage $p\in\mathcal{P}$, we consider two scoring signals. We first use a frozen semantic encoder $f(\cdot)$ to compute the cosine similarity $D(p)$ between query $q$ and the complete passage $p$. We then compute the entity contribution $E(p)$ according to the activated entity scores $a(e)$ obtained from Relation-Guided Path Propagation and the occurrence counts $n(e,p)$ of entities in the passage. The two signals jointly form the initial passage importance score
\begin{equation}
\begin{aligned}
h(p)\\
&=D(p)+\widehat{E}(p) =D(p) \\
&+\widehat{
    \sum_{e\in\mathcal{E}_a\cap\mathcal{E}(p)}
    a(e)[1+\ln(1+n(e,p))]
}
\end{aligned}
\end{equation}
where $\widehat{E}(p)$ denotes the max-normalized entity contribution and $\mathcal{E}(p)$ denotes the entity set of passage $p$. By fusing query semantic relevance with relation-guided entity importance, we can identify passages that are relevant to the query and contain important activated entities.

SynCoRAG then performs Personalized PageRank, abbreviated as PPR, on the entity-passage bipartite graph. Entity nodes use the activation scores $a(e)$ obtained in the first stage as initial importance, and passage nodes are initialized with the initial passage importance $h(p)$. PPR iteratively propagates and aggregates global importance through connections between entities and passages, which jointly considers entity activation results, passage relevance, and the association structure in the corpus graph. Finally, we sort passage nodes in descending order of their PPR scores, select the Top-$K_p$ passages, and obtain the candidate set $\mathcal{P}_c$.

\subsubsection{Coverage-Aware Evidence Selection}

After Global Context-Aware Retrieval, SynCoRAG obtains the candidate passage set $\mathcal{P}_c$ and their PPR importance scores $z_p$. Ranking solely by PPR scores may cause multiple high-scoring passages to concentrate on the same query relation, which leads to missing evidence required by other relations. To this end, we further use relation contribution gains to adjust the selection priority of candidate passages. For a query relation $r_i\in\mathcal{Q}$, we first use activated entities with higher scores to locate sentences containing these entities in candidate passages. We then extract the sentences before and after each located sentence as its local context and deduplicate overlapping context sentences. On this basis, we count the occurrence frequencies of matched lemmas in the local context according to the predicate lemma set $\mathcal{L}(r_i)$ of the query relation to obtain a relation-level contribution score $L_i(p)$. This score equals the sum of $1+\ln(1+n(u,p))$ over matched lemmas $u$ in the local context, where $n(u,p)$ is the occurrence count of lemma $u$ in passage $p$ and $\mathcal{L}(p)$ is the lemma set of passage $p$. We perform max normalization on the contribution of each relation within the candidate passage set to obtain $\widehat{L}_i(p)$, which identifies the contribution differences of different passages to each query relation.

Let $\mathcal{D}_t$ denote the currently selected evidence set. To reduce redundant relation cues, we record the maximum contribution of selected passages to each query relation and compute the relation contribution gain brought by a candidate passage

\begin{equation}
	\Delta_L(p\mid\mathcal{D}_t)=
	\sum_{r_i\in\mathcal{Q}}
	\max\left(
	0,\widehat{L}_i(p)-
	\max_{p'\in\mathcal{D}_t}\widehat{L}_i(p')
	\right)
\end{equation}

When $\mathcal{D}_t$ is empty, the inner maximum is initialized to 0. The metric measures how many relation cues a candidate passage can supplement relative to the selected evidence, which prioritizes passages that improve the current relation coverage. During evidence selection, we use PPR importance scores as the primary basis and relation contribution gains as auxiliary signals. We separately normalize the PPR scores and relation contribution gains of candidate passages to construct a joint selection score

\begin{equation}
	S(p\mid\mathcal{D}_t)
	=
	\eta\widehat{z}_p+
	(1-\eta)\widehat{\Delta}_L(p\mid\mathcal{D}_t)
\end{equation}

where $0.5<\eta<1$, $\widehat{z}_p$ and $\widehat{\Delta}_L$ denote the normalized PPR score and relation contribution gain respectively, and $\eta$ ensures that global passage importance dominates. We select passages step by step according to the joint score and update $\mathcal{D}_t$ after each selection until a predefined number of passages or the token budget limit is reached. Finally, we deduplicate the selected passages and retain the original text and source information to obtain evidence set $\mathcal{D}$, which is fed into a fixed-parameter large language model $g$ to generate answer $y=g(q,\mathcal{D})$.

\section{Experiment}
\subsection{Dataset}

We evaluate the effectiveness of our method on four benchmark datasets, including three general multi-hop question answering datasets HotpotQA \cite{hotpotqa}, 2WikiMultiHopQA \cite{2wiki}, and MuSiQue \cite{musique}, as well as a domain-specific dataset Medical \cite{medical}. HotpotQA requires models to locate supporting passages among many distractor documents and complete cross-document reasoning. 2WikiMultiHopQA is built on Wikipedia and requires integrating information from two to four articles to form a complete reasoning chain. MuSiQue contains two-hop to four-hop sequential reasoning questions and focuses on multi-step logical derivation and evidence coherence. To ensure a fair comparison, we follow the experimental protocol of HippoRAG and LinearRAG and select 1,000 questions from each of the three datasets as the validation set for evaluation. Medical comes from GraphRAG-Bench and is built on clinical guidelines. It covers four task types, including factual retrieval, complex reasoning, context summarization, and creative generation, which is used to verify generalization ability in a specialized domain.

\subsection{Baselines}
To comprehensively verify the effectiveness of our method, we select nine representative baseline models for comparison, covering traditional retrieval-augmented generation and graph-based retrieval-augmented generation. For traditional methods, Vanilla RAG Top-5 uses dense vector retrieval to retrieve the top five relevant passages and combines chain-of-thought prompting to generate answers. For explicit relation graph and hierarchical tree methods, RAPTOR \cite{paptor} uses recursive clustering and abstractive summarization to build a hierarchical tree index, G-retriever \cite{gretriever} models subgraph retrieval as a Prize-Collecting Steiner Tree optimization problem, and LightRAG \cite{lightrag} integrates fine-grained entity relations with coarse-grained topic structures to achieve dual-level retrieval. In addition, HippoRAG \cite{hipporag} performs Personalized PageRank retrieval over an extracted knowledge graph, GFM-RAG \cite{gfmrag} introduces a graph foundation model to enhance multi-hop retrieval capability, and HippoRAG2 \cite{hipporag2} further optimizes passage context fusion and seed node selection. For relation-free graph methods, LinearRAG \cite{linearrag} constructs a tri-graph containing passages, sentences, and entities and combines local semantic bridging with global PageRank for retrieval. FlowRAG \cite{flowrag} introduces summary nodes on this basis to construct a four-level heterogeneous graph and uses dual-granularity activation and term-frequency-weighted flow to extract explicit reasoning paths.

\subsection{Evaluation Metrics}
To comprehensively evaluate retrieval capability and generation quality, we follow the evaluation protocol of LinearRAG and FlowRAG and construct metrics from two dimensions, namely end-to-end question answering performance and retrieval quality. End-to-end question answering performance adopts Contain-Match Accuracy, abbreviated as Contain-Acc, and LLM-based evaluation accuracy, abbreviated as GPT-Acc. Contain-Acc checks whether the golden answer appears in the generated response and measures the hit rate of key information. GPT-Acc uses a large language model to judge the semantic consistency between the predicted answer and the golden answer, which evaluates generation correctness more accurately. Since the golden answers in the Medical dataset are mostly long descriptive texts, we use only GPT-Acc for evaluation. Retrieval quality adopts context relevance and evidence recall from GraphRAG-Bench. The former measures the semantic alignment between retrieved passages and the query, and the latter evaluates whether the retrieved content fully covers the key evidence required for answering.

\subsection{Implementations}
To ensure fair and consistent experiments, all retrieval-augmented generation methods uniformly adopt all-mpnet-base-v2 as the embedding model, and the number of retrieved passages is fixed at 5. GPT-4o-mini serves as the large language model backbone for both answer generation and automatic evaluation. In the offline indexing and syntactic parsing stages, we use the lightweight tool spaCy to perform named entity recognition, part-of-speech tagging, and dependency parsing, which incurs no large language model invocation overhead. All experiments are conducted in a unified hardware environment equipped with an NVIDIA GeForce RTX 4090 D GPU with 24GB of memory and an Intel Xeon Gold 6430 processor.

\subsection{Main Results}

\begin{table*}[t]
\centering
\footnotesize
\setlength{\tabcolsep}{5pt}   
\renewcommand{\arraystretch}{1.15}
\begin{tabular}{lccccccc}
    \toprule
    \multirow{2}{*}{\textbf{Method}} & \multicolumn{2}{c}{\textbf{HotpotQA}} & \multicolumn{2}{c}{\textbf{2Wiki}} & \multicolumn{2}{c}{\textbf{MuSiQue}} & \textbf{Medical} \\
    \cmidrule(lr){2-3} \cmidrule(lr){4-5} \cmidrule(lr){6-7} \cmidrule(lr){8-8}
    & \textbf{Contain-ACC} & \textbf{LLM-ACC} & \textbf{Contain-ACC} & \textbf{LLM-ACC} & \textbf{Contain-ACC} & \textbf{LLM-ACC} & \textbf{LLM-ACC} \\
    \midrule
    Vanilla RAG & 55.70 & 58.60 & 48.60 & 43.00 & 26.10 & 29.60 & 61.68 \\
    G-retriever & 42.20 & 40.60 & 46.60 & 27.10 & 14.40 & 15.50 & 50.36 \\
    RAPTOR      & 55.90 & 58.30 & 50.10 & 42.10 & 23.30 & 27.40 & 55.75 \\
    LightRAG    & 60.30 & 59.50 & 55.20 & 39.00 & 27.40 & 28.60 & 54.36 \\
    HippoRAG    & 57.00 & 59.30 & 66.10 & 59.90 & 29.30 & 24.10 & 55.04 \\
    GFM-RAG     & 62.70 & 65.60 & 66.80 & 59.50 & 29.90 & 34.60 & 56.07 \\
    HippoRAG2   & 62.90 & 64.30 & 62.70 & 55.00 & 31.00 & 35.00 & 60.77 \\
    LinearRAG   & 63.40 & 65.40 & 68.20 & 63.10 & 33.40 & 36.50 & 63.82 \\
    FlowRAG     & 63.90 & 65.70 & 67.80 & 62.60 & 31.70 & 35.40 & 63.09 \\
    \midrule
    \rowcolor{lightblue}
    \textbf{Proposed} & \textbf{64.10} & \textbf{66.20} & \textbf{71.50} & \textbf{65.90} & \textbf{33.70} & \textbf{38.20} & \textbf{64.84} \\
    \bottomrule
\end{tabular}
\caption{Performance comparison of different RAG methods across four datasets (HotpotQA, 2Wiki, MuSiQue, and Medical) evaluated by Contain-ACC and LLM-ACC. The best results are highlighted in bold, and the proposed method is shaded in light blue}
\label{tab:main_results}
\end{table*}

To verify the effectiveness of our method on multi-hop question answering and domain-specific tasks, we use four benchmark datasets and unified embedding, retrieval, and generation settings and evaluate performance from two dimensions, namely end-to-end question answering performance and retrieval quality.

On HotpotQA, our method achieves Contain-Acc and GPT-Acc of 64.10 and 66.20, which are higher than 62.90 and 64.30 of HippoRAG2 and also higher than 63.40 and 65.40 of LinearRAG. GFM-RAG achieves a Contain-Acc of 62.70, which is close to our method, but its GPT-Acc is 65.60, which is slightly lower. On 2Wiki, our method achieves 71.50 and 65.90, which are higher than 66.10 and 59.90 of HippoRAG and 66.80 and 59.50 of GFM-RAG. HippoRAG2 drops to 62.70 and 55.00, which indicates that relation graph methods fluctuate considerably across datasets. On MuSiQue, our method achieves 33.70 and 38.20, which are higher than 31.00 and 35.00 of HippoRAG2 and 33.40 and 36.50 of LinearRAG. FlowRAG achieves 31.70 and 35.40. On Medical, our method achieves a GPT-Acc of 64.84, which is higher than 60.77 of HippoRAG2 and 63.82 of LinearRAG. Vanilla RAG achieves 61.68. G-retriever and RAPTOR show relatively low overall performance. LightRAG achieves a Contain-Acc of 60.30 on HotpotQA but only 39.00 GPT-Acc on 2Wiki. Overall, our method maintains the highest or near-highest results on all tasks, shows stable cross-task performance, and leads simultaneously in multi-hop question answering and the medical domain.

In summary, our method achieves the highest results on all four datasets with small cross-task fluctuation and good robustness. Its relation-free graph retrieval and global aggregation strategy are effective on complex multi-hop question answering and domain-specific tasks, which provides stable performance and practical value.

\subsection{Efficiency Analysis}

\begin{table*}[t]
\centering
\footnotesize
\setlength{\tabcolsep}{22pt}
\renewcommand{\arraystretch}{1.15}
\begin{tabular}{lcccc}
    \toprule
    \multirow{2}{*}{\textbf{Method}} & \multicolumn{2}{c}{\textbf{Time (s)}} & \multicolumn{2}{c}{\textbf{Token Consumption ($\times 10^6$)}} \\
    \cmidrule(lr){2-3} \cmidrule(lr){4-5}
    & \textbf{Indexing} & \textbf{Retrieval (Avg.)} & \textbf{Prompt} & \textbf{Completion} \\
    \midrule
    G-retriever & 2745.94 & 11.487 & 6.05 & 2.26 \\
    RAPTOR      & 1323.57 & 0.062  & 0.81 & 0.03 \\
    LightRAG    & 4933.22 & 10.963 & 35.52 & 51.16 \\
    HippoRAG    & 936.00  & 1.461  & 3.05 & 0.98 \\
    GFM-RAG     & 1202.77 & 1.211  & 3.05 & 0.98 \\
    HippoRAG2   & 1147.01 & 1.694  & 4.98 & 1.22 \\
    \textbf{LinearRAG} & \textbf{211.05} & \textbf{0.112} & \textbf{0} & \textbf{0} \\
    \textbf{FlowRAG}   & \textbf{455.82} & \textbf{0.274} & \textbf{0.78} & \textbf{0.04} \\
    \midrule
    \rowcolor{lightblue}
    \textbf{Proposed}  & 228.65 & 0.163 & 0 & 0 \\
    \bottomrule
\end{tabular}
\caption{Efficiency and token consumption comparison across different methods, including indexing time, average retrieval time, and prompt/completion token usage ($\times 10^6$). Our proposed method is shaded in light blue.}
\label{tab:efficiency_comparison}
\end{table*}

We compare the runtime and token overhead of different graph retrieval methods. Our method achieves zero token consumption and maintains leading performance in indexing and retrieval speed.

Methods that rely on complex graph structures and explicit relation extraction usually incur high computational and financial costs. LightRAG has an indexing time of 4933.22 seconds and a retrieval latency of 10.963 seconds, and it consumes 35.52 million input tokens and 51.16 million output tokens, which makes its overall efficiency the lowest. G-retriever requires 2745.94 seconds for indexing and 11.487 seconds for retrieval. The indexing time of HippoRAG, GFM-RAG, and HippoRAG2 ranges from 936.00 to 1202.77 seconds, and their retrieval time ranges from about 1.2 to 1.7 seconds, but they still consume millions of tokens. RAPTOR has the fastest retrieval speed of 0.062 seconds and low token overhead, but recursive summarization increases its indexing time to 1323.57 seconds. Relation-free graph methods show clear advantages in efficiency. LinearRAG has the shortest indexing time of 211.05 seconds, a retrieval latency of 0.112 seconds, and zero token consumption. Although FlowRAG outperforms traditional graph methods, the introduction of summary nodes produces 0.78 million input tokens and 0.04 million output tokens, increases its indexing time to 455.82 seconds, and its retrieval time is 0.274 seconds.

In summary, our method requires 228.65 seconds for indexing and 0.163 seconds for retrieval with zero token overhead, which provides high computational efficiency and practical value.

\subsection{Hyperparameter Sensitivity Analysis}

\begin{figure*}[t]
    \centering
    \begin{subfigure}[b]{0.32\textwidth}
        \centering
        \includegraphics[width=\textwidth]{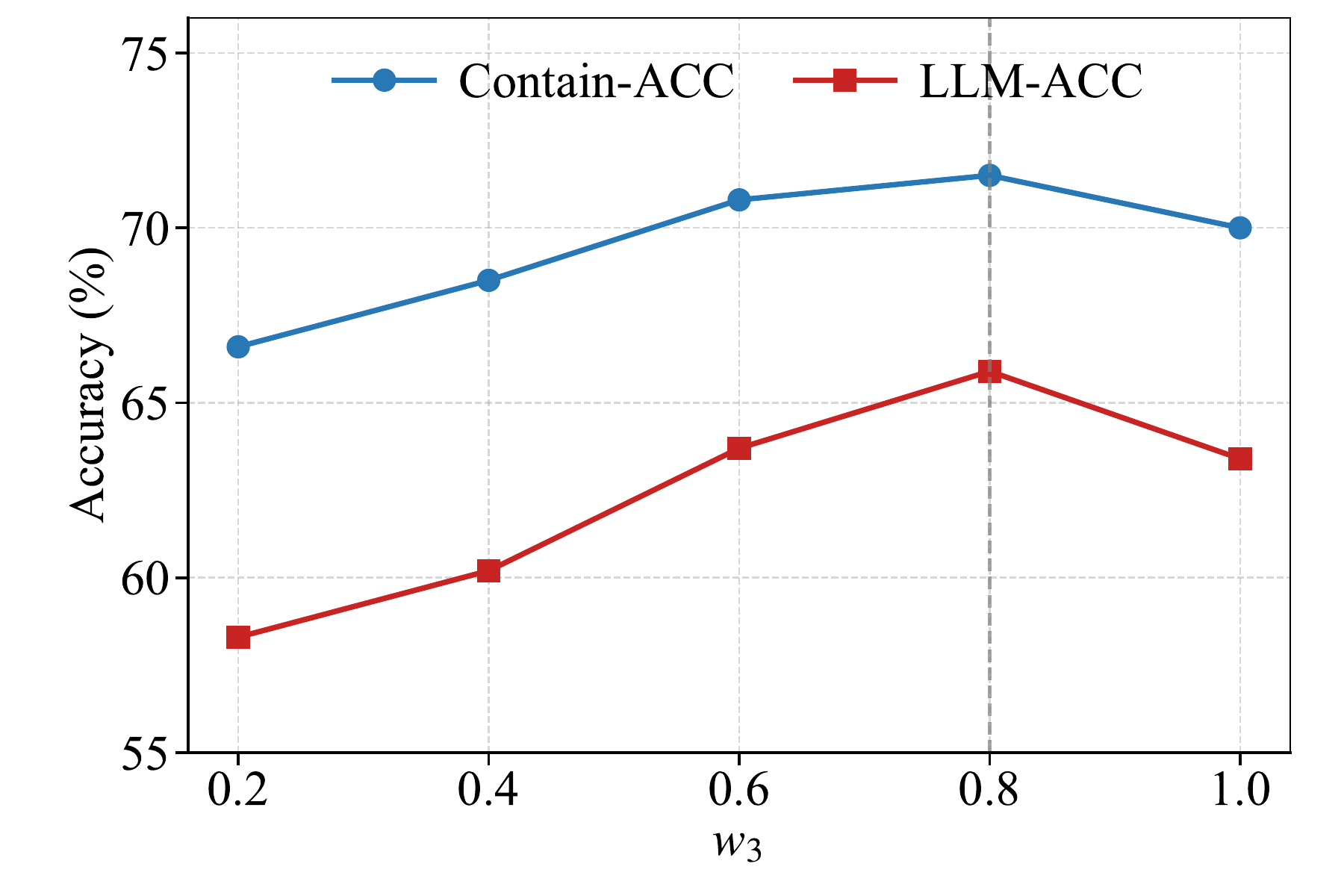}
        \caption{Sensitivity to $w_3$}
        \label{fig:sens_w3}
    \end{subfigure}
    \hfill
    \begin{subfigure}[b]{0.32\textwidth}
        \centering
        \includegraphics[width=\textwidth]{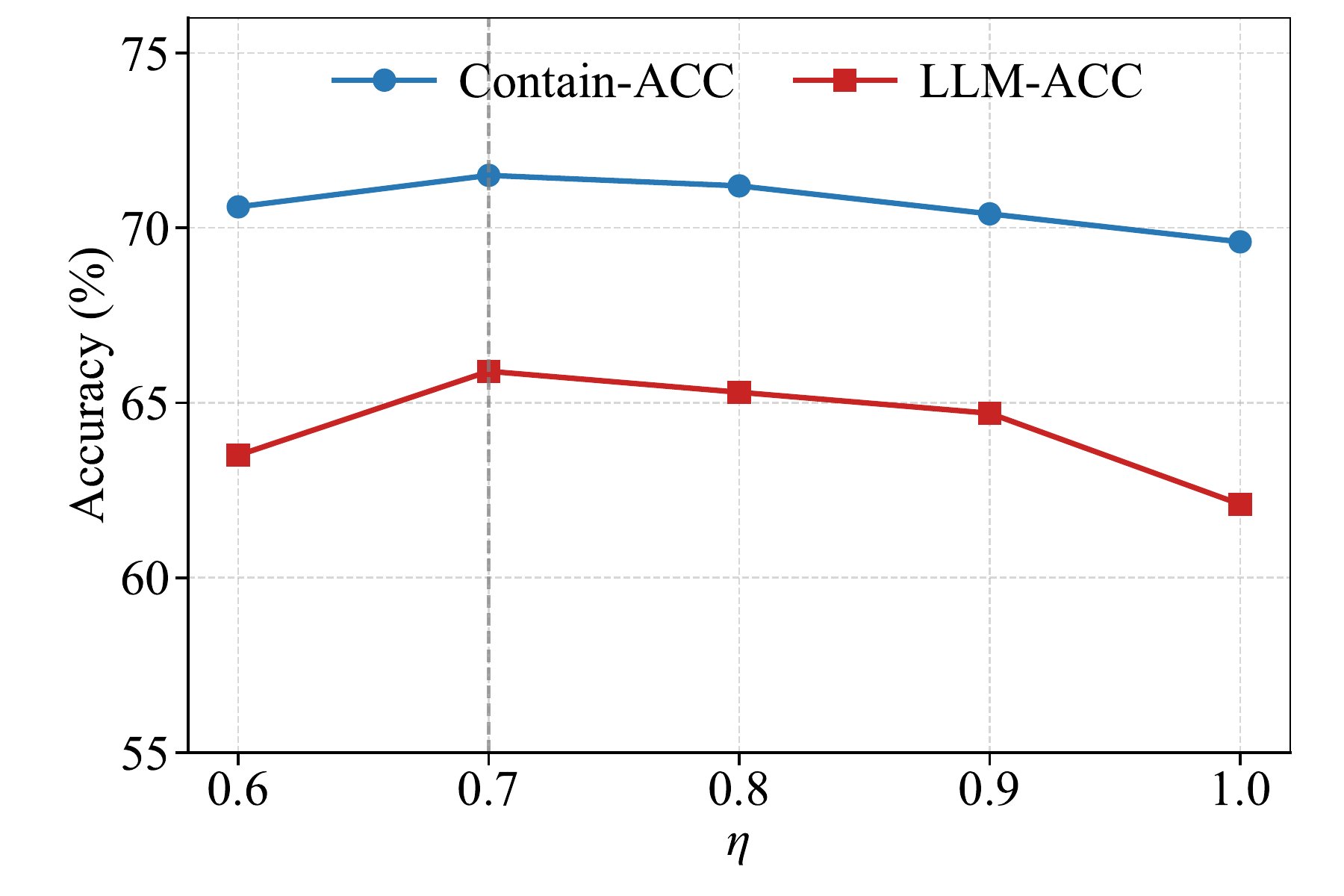}
        \caption{Sensitivity to $\eta$}
        \label{fig:sens_eta}
    \end{subfigure}
    \hfill
    \begin{subfigure}[b]{0.32\textwidth}
        \centering
        \includegraphics[width=\textwidth]{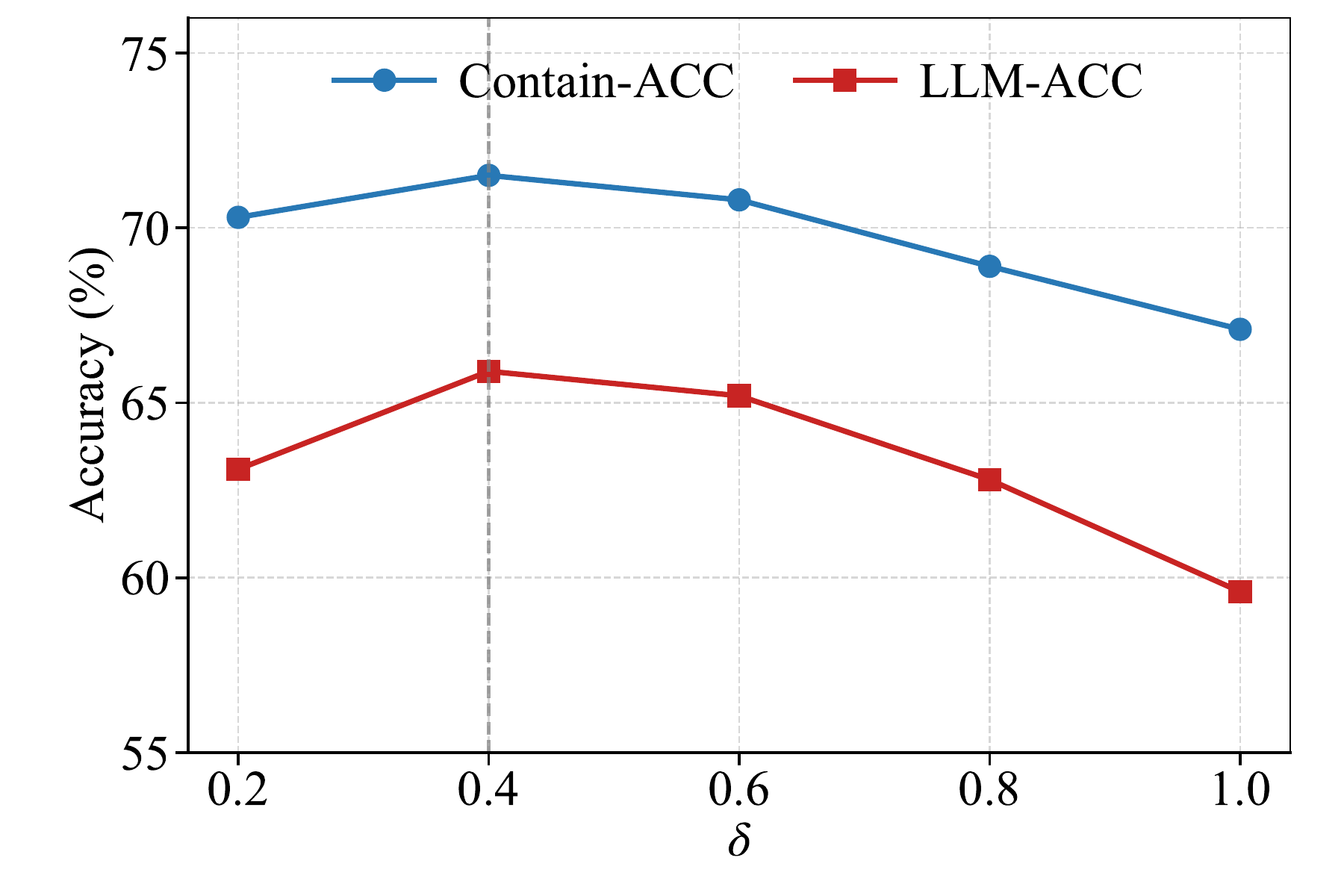}
        \caption{Sensitivity to $\delta$}
        \label{fig:sens_delta}
    \end{subfigure}
    \caption{Hyperparameter sensitivity analysis of $w_3$, $\eta$, and $\delta$ on the 2Wiki dataset in terms of Contain-ACC and LLM-ACC. The vertical dashed lines indicate the default hyperparameter settings.}
    \label{fig:hparam_sensitivity}
\end{figure*}

We evaluate the sensitivity of our method to the semantic weight $w_3$, the coverage trade-off coefficient $\eta$, and the dynamic pruning threshold $\delta$ on the 2Wiki dataset.

Regarding the semantic weight $w_3$, the performance of our method first increases and then decreases as $w_3$ grows. When $w_3$ is 0.2, the model over-relies on local syntactic matching and weakens dense semantic recall, which reduces Contain-ACC and LLM-ACC to 66.60 and 58.30, respectively. When $w_3$ increases to 0.8, semantic similarity and lightweight syntactic gain reach the best balance, and the two metrics reach 71.50 and 65.90, respectively. When $w_3$ further increases to 1.0, syntactic constraints no longer take effect, and performance drops to 70.00 and 63.40. The results indicate that integrating syntactic knowledge is effective.

Regarding the coverage trade-off coefficient $\eta$, our method performs robustly in the range from 0.6 to 0.9. When $\eta$ is 0.7, Contain-ACC reaches its peak of 71.50 and LLM-ACC is 65.90, which achieves the best overall performance. When $\eta$ is 0.8, LLM-ACC slightly increases to 65.30, but Contain-ACC slightly decreases to 71.20. When $\eta$ increases to 1.0, the model degenerates into passage ranking that relies only on global importance, and the two metrics drop to 69.60 and 62.10, respectively. The results show that introducing relation coverage gain alleviates the omission of multi-hop evidence.

Regarding the dynamic pruning threshold $\delta$, our method achieves the best overall performance at $\delta=0.4$, where Contain-ACC is 71.50 and LLM-ACC is 65.90. When $\delta$ decreases to 0.2, too many weakly relevant entities are retained and introduce propagation noise, which reduces the two metrics to 70.30 and 63.10. When $\delta$ increases to 0.8 and above, effective multi-hop bridging paths are truncated prematurely, and performance drops significantly to 67.10 and 59.60 at $\delta=1.0$.

In summary, our method fluctuates slightly within a reasonable parameter range and has good hyperparameter robustness. Considering both metrics, we finally choose $w_3=0.8$, $\eta=0.7$, and $\delta=0.4$ as the default configuration.

\subsection{Ablation Study}

\begin{table*}[t]
\centering
\footnotesize
\setlength{\tabcolsep}{4pt}   
\renewcommand{\arraystretch}{1.15}
\begin{tabular}{lccccccc}
    \toprule
    \multirow{2}{*}{\textbf{Components}} & \multicolumn{2}{c}{\textbf{HotpotQA}} & \multicolumn{2}{c}{\textbf{2Wiki}} & \multicolumn{2}{c}{\textbf{MuSiQue}} & \textbf{Medical} \\
    \cmidrule(lr){2-3} \cmidrule(lr){4-5} \cmidrule(lr){6-7} \cmidrule(lr){8-8}
    & \textbf{Contain-ACC} & \textbf{LLM-ACC} & \textbf{Contain-ACC} & \textbf{LLM-ACC} & \textbf{Contain-ACC} & \textbf{LLM-ACC} & \textbf{Contain-ACC} \\
    \midrule
    Baseline & 63.40 & 65.40 & 68.20 & 63.10 & 33.40 & 36.50 & 63.82 \\
    w/o SGP   & 63.80 & 65.60 & 68.10 & 63.40 & \textbf{33.70} & \textbf{38.40} & 64.26 \\
    w/o CER  & \textbf{63.60} & \textbf{65.90} & \textbf{71.20} & \textbf{65.10} & 33.20 & 36.70 & \textbf{64.69} \\
    \rowcolor{lightblue}
    Proposed & \textbf{64.10} & \textbf{66.20} & \textbf{71.50} & 65.90 & \textbf{33.70} & \textbf{38.20} & \textbf{64.84} \\
    \bottomrule
\end{tabular}
\caption{Performance comparison of different components across four datasets (HotpotQA, 2Wiki, MuSiQue, and Medical) evaluated by Contain-ACC and LLM-ACC. The best results are highlighted in bold, and the proposed method is shaded in light blue.}
\label{tab:components_results}
\end{table*}

We conduct this experiment to verify the effectiveness of the relation-constrained graph propagation module SGP and the coverage-aware evidence selection module CER. We remove one module at a time to construct variants and compare them with baseline models.

Module SGP improves the accuracy of multi-hop relation matching and domain-specific retrieval. Compared with the baseline model, the w/o CER variant that retains only module SGP increases Contain-ACC from 68.20 to 71.20 and LLM-ACC from 63.10 to 65.10 on the 2Wiki dataset, and it also increases the Medical metric from 63.82 to 64.69. After module SGP is removed from the full version to obtain the w/o SGP variant, the two accuracies on 2Wiki decrease by 3.40 and 1.50 respectively, and HotpotQA and Medical also drop noticeably. These results indicate that syntactic constraints suppress relation mismatch during entity propagation and provide more accurate candidate entities for our method.

Module CER shows a clear advantage in evidence completion on complex long-chain reasoning tasks. On the MuSiQue dataset, which emphasizes multi-step sequential reasoning, the w/o SGP variant that introduces only module CER increases LLM-ACC from the baseline value of 36.50 to 38.40 and increases Contain-ACC to 33.70. After module CER is removed, our method decreases to 36.70 in LLM-ACC on MuSiQue, and the performance on HotpotQA and Medical also declines. These results indicate that the evidence selection strategy based on marginal relation gain alleviates passage redundancy and prevents breakage of critical reasoning chains.

Overall, module SGP ensures local relation propagation precision, and module CER strengthens global evidence coverage, which makes the two modules complementary. With both modules combined, our method achieves the best overall performance on all datasets, which validates the effectiveness of the overall architecture.

\section{Conclusion}

In this paper, we propose a relation-free graph retrieval-augmented generation framework named SynCoRAG for multi-hop question answering, which aims to address relation mismatch and insufficient evidence coverage in existing relation-free graph methods. We first construct a lightweight syntactic hierarchical graph that integrates predicate lemmas, dependency roles, and negation markers and perform relation-constrained entity propagation through role-decoupled sparse matrix multiplication, which effectively reduces relation ambiguity and path noise in multi-hop retrieval. We then combine global Personalized PageRank importance with marginal relation coverage gain to select complementary original evidence within a limited budget, which alleviates passage redundancy and preserves the integrity of reasoning chains. Experimental results on four benchmark datasets show that the proposed method outperforms existing methods in question answering accuracy and achieves zero token consumption and efficient retrieval performance. In future work, we will further explore finer-grained relation matching mechanisms to handle complex reasoning scenarios.


\bibliography{custom}

\appendix

\section{Additional Experiment}
\label{sec:appendix}

\subsection{Retrieval Quality Evaluation}

\begin{table*}[t]
\centering
\footnotesize
\setlength{\tabcolsep}{7pt}   
\renewcommand{\arraystretch}{1.15}
\begin{tabular}{lcccccccc}
    \toprule
    \multirow{2}{*}{\textbf{Method}} & \multicolumn{2}{c}{\textbf{Fact Retrieval}} & \multicolumn{2}{c}{\textbf{Complex Reasoning}} & \multicolumn{2}{c}{\textbf{Contextual}} & \multicolumn{2}{c}{\textbf{Creative Generation}} \\
    \cmidrule(lr){2-3} \cmidrule(lr){4-5} \cmidrule(lr){6-7} \cmidrule(lr){8-9}
    & \textbf{Recall} & \textbf{Relevance} & \textbf{Recall} & \textbf{Relevance} & \textbf{Recall} & \textbf{Relevance} & \textbf{Recall} & \textbf{Relevance} \\
    \midrule
    Vanilla RAG & 86.24 & 63.71 & 84.97 & 84.11 & 84.14 & 89.94 & 44.88 & 58.73 \\
    RAPTOR      & 85.40 & 69.38 & 89.70 & 53.20 & 88.86 & 58.73 & 72.70 & 52.71 \\
    LightRAG    & 80.32 & 41.27 & 82.91 & 42.79 & 85.71 & 43.11 & 81.34 & 45.17 \\
    HippoRAG    & 87.25 & 52.44 & 83.80 & 42.19 & 83.46 & 49.13 & 81.66 & 45.03 \\
    GFM-RAG     & 90.08 & 57.90 & 85.03 & 33.06 & 78.62 & 40.14 & 83.51 & 22.87 \\
    LinearRAG   & \textbf{89.44} & \textbf{86.25} & \textbf{85.76} & \textbf{78.00} & \textbf{91.70} & \textbf{87.54} & \textbf{88.55} & \textbf{70.48} \\
    FlowRAG     & \textbf{89.07} & \textbf{82.88} & \textbf{86.44} & \textbf{67.98} & \textbf{90.66} & \textbf{82.60} & \textbf{93.39} & \textbf{66.27} \\
    \rowcolor{lightblue}
    Proposed    & \textbf{90.35} & \textbf{86.98} & \textbf{87.72} & \textbf{73.28} & \textbf{92.39} & \textbf{87.20} & \textbf{85.54} & \textbf{75.30} \\
    \bottomrule
\end{tabular}
\caption{Performance comparison of different methods across four task categories (Fact Retrieval, Complex Reasoning, Contextual, and Creative Generation) evaluated by Recall and Relevance. The proposed method is shaded in light blue.}
\label{tab:method_comparison}
\end{table*}

\begin{table*}[t]
\centering
\footnotesize
\setlength{\tabcolsep}{3pt}   
\renewcommand{\arraystretch}{1.15}
\begin{tabular}{lccccccc}
    \toprule
    \multirow{2}{*}{\textbf{Method}} & \multicolumn{2}{c}{\textbf{HotpotQA}} & \multicolumn{2}{c}{\textbf{2Wiki}} & \multicolumn{2}{c}{\textbf{MuSiQue}} & \textbf{Medical} \\
    \cmidrule(lr){2-3} \cmidrule(lr){4-5} \cmidrule(lr){6-7} \cmidrule(lr){8-8}
    & \textbf{Contain-ACC} & \textbf{LLM-ACC} & \textbf{Contain-ACC} & \textbf{LLM-ACC} & \textbf{Contain-ACC} & \textbf{LLM-ACC} & \textbf{LLM-ACC} \\
    \midrule
    \rowcolor{lightblue}
    all-mpnet-base-v2 & \textbf{64.10} & \textbf{66.20} & \textbf{71.50} & \textbf{65.90} & \textbf{33.70} & \textbf{38.20} & \textbf{64.84} \\
    all-MiniLM-L6-v2  & 63.90 & 65.40 & 70.60 & 65.50 & 33.30 & 37.50 & 64.11 \\
    bge-large-en-v1.5 & 65.60 & 67.30 & 70.30 & 65.60 & 33.10 & 36.80 & 65.08 \\
    e5-large-v2       & 66.20 & 67.80 & 70.80 & 65.10 & 33.60 & 38.30 & 64.50 \\
    \bottomrule
\end{tabular}
\caption{Performance comparison of different embedding models across four datasets (HotpotQA, 2Wiki, MuSiQue, and Medical) evaluated by Contain-ACC and LLM-ACC. The default configuration (Proposed) is shaded in light blue.}
\label{tab:embedding_results}
\end{table*}

\begin{table*}[t]
\centering
\footnotesize
\setlength{\tabcolsep}{2pt}   
\renewcommand{\arraystretch}{1.15}
\begin{tabular}{llccccccc}
    \toprule
    \multirow{2}{*}{\textbf{Model}} & \multirow{2}{*}{\textbf{Method}} & \multicolumn{2}{c}{\textbf{HotpotQA}} & \multicolumn{2}{c}{\textbf{2Wiki}} & \multicolumn{2}{c}{\textbf{MuSiQue}} & \textbf{Medical} \\
    \cmidrule(lr){3-4} \cmidrule(lr){5-6} \cmidrule(lr){7-8} \cmidrule(lr){9-9}
    & & \textbf{Contain-ACC} & \textbf{LLM-ACC} & \textbf{Contain-ACC} & \textbf{LLM-ACC} & \textbf{Contain-ACC} & \textbf{LLM-ACC} & \textbf{LLM-ACC} \\
    \midrule
    \multirow{3}{*}{gpt-4o-mini} 
    & LinearRAG & 63.40 & 65.40 & 68.20 & 63.10 & 33.40 & 36.50 & 63.82 \\
    & FlowRAG   & 63.90 & 65.70 & 67.80 & 62.60 & 31.70 & 35.40 & 63.09 \\
    & \cellcolor{lightblue}Proposed & \cellcolor{lightblue}\textbf{64.10} & \cellcolor{lightblue}\textbf{66.20} & \cellcolor{lightblue}\textbf{71.50} & \cellcolor{lightblue}\textbf{65.90} & \cellcolor{lightblue}\textbf{33.70} & \cellcolor{lightblue}\textbf{38.20} & \cellcolor{lightblue}\textbf{64.84} \\
    \midrule
    \multirow{3}{*}{gpt-6-luna} 
    & LinearRAG & 72.40 & 85.20 & 76.20 & 84.70 & 46.70 & 60.40 & 65.32 \\
    & FlowRAG   & 71.10 & 83.80 & 75.70 & 83.80 & 45.40 & 58.10 & 64.26 \\
    & \cellcolor{lightblue}Proposed & \cellcolor{lightblue}\textbf{73.80} & \cellcolor{lightblue}\textbf{86.50} & \cellcolor{lightblue}\textbf{79.40} & \cellcolor{lightblue}\textbf{86.60} & \cellcolor{lightblue}\textbf{48.90} & \cellcolor{lightblue}\textbf{62.50} & \cellcolor{lightblue}\textbf{68.67} \\
    \midrule
    \multirow{3}{*}{deepseek-4.1-flash} 
    & LinearRAG & 77.30 & 88.30 & 84.90 & 86.20 & 52.10 & 62.60 & 67.94 \\
    & FlowRAG   & 77.10 & 87.90 & 84.20 & 86.50 & 51.30 & 61.80 & 66.73 \\
    & \cellcolor{lightblue}Proposed & \cellcolor{lightblue}\textbf{78.70} & \cellcolor{lightblue}\textbf{89.70} & \cellcolor{lightblue}\textbf{86.70} & \cellcolor{lightblue}\textbf{89.10} & \cellcolor{lightblue}\textbf{52.30} & \cellcolor{lightblue}\textbf{63.30} & \cellcolor{lightblue}\textbf{69.50} \\
    \bottomrule
\end{tabular}
\caption{Performance comparison of different methods across various backbone models and four datasets (HotpotQA, 2Wiki, MuSiQue, and Medical) evaluated by Contain-ACC and LLM-ACC. The best results within each backbone group are highlighted in bold, and the proposed method is shaded in light blue.}
\label{tab:backbone_results}
\end{table*}

We evaluate retrieval quality on the four progressive tasks of the Medical dataset and examine the synergistic gains of syntactic constrained propagation and coverage-aware selection in terms of recall and relevance.

The overall comparison shows that traditional graph retrieval methods generally suffer from an imbalance between high recall and low relevance. The relevance of LightRAG, HippoRAG, and GFM-RAG is generally below 58 across tasks and even drops to the range from 22.87 to 45.17 on complex reasoning and creative generation tasks, which indicates that explicit relation extraction introduces considerable retrieval noise. Vanilla RAG maintains high relevance of 84.11 and 89.94 on complex reasoning and context summarization tasks, but its recall on creative generation is only 44.88, which makes it difficult to support cross-document evidence integration. In contrast, relation-free graph methods significantly improve this trade-off. Our method achieves both the highest recall of 90.35 and relevance of 86.98 on factual retrieval and comprehensively outperforms LinearRAG and FlowRAG. On complex reasoning and context summarization tasks, our method achieves recall of 87.72 and 92.39 respectively, which are higher than those of LinearRAG and FlowRAG. Its recall on context summarization ranks first among all methods, and its relevance remains at a high level of 87.20. On creative generation, our method achieves the highest relevance of 75.30, which improves over LinearRAG and FlowRAG by 4.82 and 9.03 respectively, while maintaining recall at 85.54. These results indicate that syntactic constraints can accurately filter irrelevant paths and that coverage-aware selection can complete key evidence while ensuring context purity.

Our method has lower recall than FlowRAG on creative generation, whose recall is 93.39, and slightly lower relevance than LinearRAG on complex reasoning. These results indicate that syntactic constraints moderately tighten the expansion scope in divergent tasks in exchange for higher relevance, and there remains room for trade-off between the two aspects.

\subsection{Comparison of Different Sentence Embedding Models}

We evaluate four mainstream sentence embedding models and examine the compatibility of syntactic constraint propagation and coverage-aware selection to assess the influence of different sentence embedding models on our method.

Our method remains stable under different embedding models, and the overall performance fluctuates slightly. On HotpotQA, e5-large-v2 achieves the highest Contain-Acc of 66.20 and LLM-ACC of 67.80, and bge-large-en-v1.5 also reaches 65.60 and 67.30, which indicates that stronger semantic representations can further improve the performance of our method. On 2Wiki, all-mpnet-base-v2 achieves the highest scores of 71.50 and 65.90. On MuSiQue, all-mpnet-base-v2 achieves the highest Contain-Acc of 33.70, and e5-large-v2 leads in LLM-ACC with 38.30. On Medical, bge-large-en-v1.5 reaches 65.08 and all-mpnet-base-v2 reaches 64.84. With the assistance of syntactic constraints and the relation coverage mechanism, the lightweight all-MiniLM-L6-v2 still maintains a relatively high level on each dataset without obvious degradation.

In summary, our method has good robustness and generality with respect to sentence embedding models. Considering both accuracy and computational efficiency, we adopt all-mpnet-base-v2 by default.

\subsection{Generalization Comparison under Different Advanced LLMs}

We compare our method with baselines under gpt-4o-mini, gpt-6-luna, and deepseek-4.1-flash to examine the cross-model generalization ability of our method.

Experimental results show that our method achieves the best results across all LLM backbones and four datasets and comprehensively outperforms LinearRAG and FlowRAG. Under gpt-4o-mini, our method achieves a Contain-Acc of 71.50 and an LLM-ACC of 65.90 on 2Wiki and also maintains a lead on MuSiQue and Medical. When the backbone is upgraded to gpt-6-luna, the advantage of our method further expands. The two metrics on HotpotQA rise to 73.80 and 86.50, the Contain-Acc on 2Wiki reaches 79.40, which is 3.20 higher than that of LinearRAG, and the LLM-ACC on Medical reaches 68.67, which is 3.35 and 4.41 higher than that of LinearRAG and FlowRAG respectively. Under the stronger deepseek-4.1-flash, our method continues to maintain a lead. The LLM-ACC on HotpotQA and 2Wiki rises to 89.70 and 89.10 respectively, and the LLM-ACC on Medical reaches 69.50. These results indicate that a more accurate and complete evidence set can form good synergy with strong reasoning models and continuously raise the performance ceiling.

Notably, under deepseek-4.1-flash, the lead of our method on MuSiQue narrows, and the improvement on Medical is lower than that on general tasks, which indicates that complex long-chain reasoning and domain-specific tasks are still limited by the underlying retrieval bottleneck.
\end{document}